# Soft Metrics: Continuous Relaxations of ChrF, BLEU, and ROUGE

**Vilém Zouhar**
ETH Zurich

**Niyati Bafna**
Johns Hopkins University

**Maike Züfle**
KIT Karlsruhe

**Evgeniia Tokarchuk**
University of Amsterdam

**Pinzhen Chen**
Queen's University Belfast

**Béni Egressy**
Aleph Alpha Research

## Abstract

Automatic surface-level metrics such as ChrF, BLEU, and ROUGE are widely used to measure the text output quality. However, their discrete operations make them non-differentiable. This means we cannot use them directly for model optimization or gradient-based analysis. This work presents soft-ChrF, soft-BLEU, and soft-ROUGE, as continuous approximations of their “hard” counterparts, by replacing discrete n-gram matching with expected n-gram counts. We show that the soft metrics are equivalent to the hard versions in deterministic cases. On probabilistic inputs, they align with expected hard scores and provide gradient directions matching REINFORCE, at substantially lower computational cost.[1]

## 1 Introduction

Automatic surface-level metrics like ChrF (Popović, 2015), BLEU (Papineni et al., 2002), and ROUGE (Lin, 2004) evaluate generated text via $n$-gram overlap with a reference, rewarding partial word and character matches unlike exact-token cross-entropy. They remain widely used for their simplicity, negligible runtime, and broad language coverage.

These metrics operate on discrete token sequences, which raises an interesting question: *Can we make them differentiable by extending them to probabilistic text sequences?* Such a “soft” version could retain the simplistic notion of n-gram overlap yet enable the computation of gradients, allowing applications to model optimization, data analysis, and interpretability studies.

This work explores this question and introduces soft-ChrF, soft-BLEU, and soft-ROUGE, which have discrete n-grams replaced by a continuous formulation based on expected counts. Operating on position-wise token probability distributions, they can be used in automatic differentiation frameworks like PyTorch.

Mathematically, we prove that the soft versions are equal to the original metrics in the deterministic case and derive upper and lower bounds. Empirically, we first compare soft scores and gradients with sampling-based estimates and REINFORCE gradients, respectively. Then, we explore three applications: directly optimizing towards a reference, training a translation model, and error localization using position information. These experiments illustrate how continuous versions of simple text metrics can be used beyond their original role.

## 2 Related Work

The mismatch between training objectives (e.g. cross-entropy) and evaluation metrics (e.g. ChrF, BLEU, ROUGE) has motivated several attempts to create differentiable surrogate losses. Zhukov et al. (2018); Casas et al. (2018); Wang et al. (2019) propose differentiable versions of BLEU, though these are either lower-bound only, unbounded, or without any guarantees. The alternative, the REINFORCE algorithm (Williams, 1992) provides an unbiased gradient estimator for non-differentiable functions, but it requires drawing tens of thousands of samples, which incurs a massive impractical computational overhead.

## 3 Metrics

### 3.1 Hard Metrics (discrete)

Suppose we have a reference sequence $r = \langle r_1, r_2, ..., r_{-1} \rangle$ and a hypothesis $h = \langle h_1, h_2, ..., h_{-1} \rangle$. Then we can use metrics, such as ChrF and BLEU, to quantify their similarity.[2] For example:

[1] Correspondence vzouhar@ethz.ch
Code github.com/zouharvi/soft-metrics
Package pypi.org/project/soft-metrics

[2] Some implementations (Post, 2018) of these metrics use additional pre-processing, such as removing filler words or stemming them. We do not replicate these steps for simplicity.

$$\mathrm{ChrF}(\textit{“agile brownish foxie”}, \textit{“quick brown fox”}) = 36.9$$
$$\mathrm{ChrF}(\textit{“quickish brownish fox”}, \textit{“quick brown fox”}) = 52.4$$

ChrF operates on characters from an alphabet $\Sigma$, while BLEU and ROUGE operate on words from $\Sigma^*$. We use $V$, which can be either. For sequences $r, h \in V^*$ and an $n$-gram $g \in V^n$, let

$$\mathrm{count}(g, r) = \sum_{i=1}^{|r|-n+1} \mathbb{1}[r_{i:i+n-1} = g] \tag{1}$$

be the number of occurrences of $g$ in $r$, and let

$$\underset{\mathrm{hard},n}{\mathrm{match}}(h, r) = \sum_{g \in V^n} \min(\mathrm{count}(g, h), \mathrm{count}(g, r)) \tag{2}$$

be the clipped $n$-gram overlap between $h$ and $r$. Then the character-level F-score (ChrF) is:

$$\mathrm{ChrF} \stackrel{\text{def}}{=} \frac{(1 + \beta^2) \cdot \mathrm{AvgPrec} \cdot \mathrm{AvgRecall}}{\beta^2 \cdot \mathrm{AvgPrec} + \mathrm{AvgRecall}}, \tag{3}$$

where the average precision and recall are:

$$\begin{aligned}
\mathrm{Prec}_n &= \frac{\underset{\mathrm{hard},n}{\mathrm{match}}(h, r)}{|h| - n + 1} & \mathrm{AvgPrec} &= \frac{1}{N} \sum_{n=1}^{N} \mathrm{Prec}_n \\
\mathrm{Recall}_n &= \frac{\underset{\mathrm{hard},n}{\mathrm{match}}(h, r)}{|r| - n + 1} & \mathrm{AvgRecall} &= \frac{1}{N} \sum_{n=1}^{N} \mathrm{Recall}_n
\end{aligned} \tag{4}$$

BLEU also relies on the clipped $n$-gram overlap, but focused only on precision. BLEU also explicitly punishes strings which are shorter than the reference using a brevity penalty:

$$\mathrm{BLEU} \stackrel{\text{def}}{=} \underbrace{\min(1, \exp(1 - |r|/|h|))}_{\text{brevity penalty}} \cdot \left( \prod_{n=1}^{N} \mathrm{Prec}_n \right)^{1/N} \tag{5}$$

ROUGE also computes word-level $n$-gram overlap and is defined as $\mathrm{ROUGE}_n \stackrel{\text{def}}{=} \mathrm{Recall}_n$.

### 3.2 Soft Metrics (differentiable)

Because computing the exact expectation of the above discrete metrics over continuous distributions is intractable, we introduce three differentiable approximations, soft-ChrF, soft-BLEU, and soft-ROUGE, all of which rely on computing expected $n$-gram overlaps. Instead of having two sequences $r$ and $h$, we have two sequences of probability distributions which are the output of the model, as in the following example:

| | | | | |
|---|---|---|---|---|
| 80% *the* | 40% *quick* | 75% *brown* | 50% *fox* | |
| 20% *a* | 35% *agile* | 15% *red* | 30% *foxie* | |
| | 15% *smart* | 10% *white* | 10% *dog* | ... |
| | 10% *lazy* | | 10% *sheep* | |

Let $\vec{h} = \langle \vec{h}_1, ..., \vec{h}_{|\vec{h}|} \rangle$ be a sequence of token distributions with $\vec{h}_i(x) = \Pr(h_i = x)$, and similarly $\vec{r}$. For sampled $h \sim \vec{h}$ and $r \sim \vec{r}$, we approximate the expected hard $n$-gram matches:

$$\underset{\substack{h \sim \vec{h} \\ r \sim \vec{r}}}{\mathbb{E}} \underset{\mathrm{hard},n}{\mathrm{match}}(h, r) = \sum_{g \in V^n} \underset{\substack{h \sim \vec{h} \\ r \sim \vec{r}}}{\mathbb{E}} [\min(\mathrm{count}(g, h), \mathrm{count}(g, r))] \tag{6}$$

The expected minimum depends on the full distribution of the two counts, so we estimate it from their means and variances. For an $n$-gram $g = \langle x_1, ..., x_n \rangle$, its expected count in the hypothesis is:

$$\mathrm{count}'(g, h) \stackrel{\text{def}}{=} \underset{h \sim \vec{h}}{\mathbb{E}} \mathrm{count}(g, h) = \sum_{i=1}^{|\vec{h}|-n+1} \prod_{k=0}^{n-1} \vec{h}_{i+k}(x_{k+1}) \tag{7}$$

and similarly $\mathrm{count}'(g, r)$, with count variances $\sigma_h^2(g)$ and $\sigma_r^2(g)$. Each product is the probability that $g$ starts at position $i$. We define three estimates of the expected clipped count:

$$\mathrm{count}^{\mathrm{upper}}(g) \stackrel{\text{def}}{=} \min(\mathrm{count}'(g, h), \mathrm{count}'(g, r)), \tag{8}$$

$$\begin{aligned}
&\mathrm{count}^{\mathrm{lower}}(g) \stackrel{\text{def}}{=} \\
&\quad \max\left(0, \frac{\mathrm{count}'(g, h) + \mathrm{count}'(g, r) - \sqrt{s(g)}}{2}\right),
\end{aligned} \tag{9}$$

$$s(g) = (\mathrm{count}'(g, h) - \mathrm{count}'(g, r))^2 + \sigma_h^2(g) + \sigma_r^2(g),$$

$$\mathrm{count}^{\mathrm{center}}(g) \stackrel{\text{def}}{=} \frac{1}{2}(\mathrm{count}^{\mathrm{upper}}(g) + \mathrm{count}^{\mathrm{lower}}(g)). \tag{10}$$

For each estimate $a \in \{\mathrm{upper}, \mathrm{lower}, \mathrm{center}\}$, the soft match sums over all $n$-grams:

$$\mathrm{match}^a_{\mathrm{soft},n}(\vec{h}, \vec{r}) \stackrel{\text{def}}{=} \sum_{g \in V^n} \mathrm{count}^a(g). \tag{11}$$

The soft metrics are the hard metrics with the hard match replaced by the specific soft match.

### 3.3 Properties of Soft Metrics

We now explain and prove theorems regarding the relationship between the soft and hard metrics. The proofs are shown in Appendix B. The first two show correctness of the upper and lower bounds:

**Theorem 1:** The upper soft metric estimate is never lower than the expected hard metric, both in deterministic and probabilistic cases. Formally, for $f$ any of ChrF, BLEU, or ROUGE:

$$\forall \vec{h}, \vec{r} : f^{\mathrm{upper}}_{\mathrm{soft}}(\vec{h}, \vec{r}) \geq \mathbb{E}_{\substack{h \sim \vec{h} \\ r \sim \vec{r}}}[f_{\mathrm{hard}}(h, r)]$$

**Theorem 2:** The lower soft match estimate is never higher than the expected hard match, both in deterministic and probabilistic cases. Formally, for every $n$-gram order $n$:

$$\forall \vec{h}, \vec{r} : \mathrm{match}^{\mathrm{lower}}_{\mathrm{soft},n}(\vec{h}, \vec{r}) \leq \mathbb{E}_{\substack{h \sim \vec{h} \\ r \sim \vec{r}}}[\mathrm{match}_{\mathrm{hard},n}(h, r)]$$

The ROUGE score is linear in the hard match, so the same bound holds. Formally, for $f$ ROUGE:

$$\forall \vec{h}, \vec{r} : f^{\mathrm{lower}}_{\mathrm{soft}}(\vec{h}, \vec{r}) \leq \mathbb{E}_{\substack{h \sim \vec{h} \\ r \sim \vec{r}}}[f_{\mathrm{hard}}(h, r)]$$

The following shows that the approximations can be arbitrarily distant with probabilistic inputs.

**Theorem 3:** In the probabilistic case, where both $\vec{h}$ and $\vec{r}$ contain distributions, the upper soft metrics can be an arbitrary overestimate of their hard counterparts. Formally, for $f$ being any of ChrF, BLEU, or ROUGE:

$$\forall \varepsilon < 1\ \exists \vec{h}, \vec{r} : f_{\text{soft}}^{\text{upper}}\left(\vec{h}, \vec{r}\right) - \mathbb{E}_{\substack{h \sim \vec{h} \\ r \sim \vec{r}}}[f_{\text{hard}}(h, r)] \geq \varepsilon$$

However, when the reference is fixed, we can prove a bound on the error that depends on $n$.

**Theorem 4:** The error is bounded when the reference $r$ is fixed. For every order $n$, a constant fraction of the upper soft match is a lower bound on the expected hard match:

$$\mathbb{E}_{h \sim \vec{h}}\left[\text{match}_{\text{hard},n}(h, r)\right] \geq \left(1 - e^{-\frac{1}{n}}\right) \cdot \text{match}_{\text{soft},n}^{\text{upper}}\left(\vec{h}, r\right)$$

Lastly, in the deterministic case, the soft metrics collapse into the true hard-metric value.

**Theorem 5:** When $h$ and $r$ are deterministic, so $\vec{h}$ and $\vec{r}$ one-hot encode discrete strings, the soft metrics are exactly equivalent to their hard counterparts:

$$\Pr\left(h \mid \vec{h}\right) = \Pr(r \mid \vec{r}) = 1 \Rightarrow f_{\text{soft}}\left(\vec{h}, \vec{r}\right) = f_{\text{hard}}(h, r)$$

# 4 Experiments

We now demonstrate empirically how close the score approximations and gradients are, and how the gradient propagation can be used in practice.

## 4.1 Empirical Differences in Scores

We first compare the score estimates between soft and hard metrics. We use data from WMT26 (Kocmi et al., 2026), which contain source texts and multiple translations by up to 30 different translation models. We compute the global ranking correlation (i.e. are all string pairs ordered the same), and per-item ranking correlation (i.e. given a single reference, are the different translations ranked the same). We estimate the hard versions of the metrics in probabilistic cases by sampling 100 strings from $\vec{h}$ and $\vec{r}$ and averaging $f_{\text{hard}}$.

Figure 1 and Table 1 confirm Theorem 5 in the deterministic case. On probabilistic inputs, the soft metrics remain closely aligned while requiring a single forward pass without sampling. Although Theorem 2 proves the lower bound only for matches and ROUGE, the lower ChrF and BLEU estimates also stay below expected hard scores in practice (Figure 2).

## 4.2 Empirical Differences in Gradients

In training, gradients propagate through the hypothesis distributions $\vec{h}$ toward a fixed reference. Since differentiating $\mathbb{E}[f_{\text{hard}}(h, r)]$ exactly is intractable, alternatives perturb inputs numerically (finite differences) or sample sequences via REINFORCE (Williams, 1992), detailed in Appendix E.

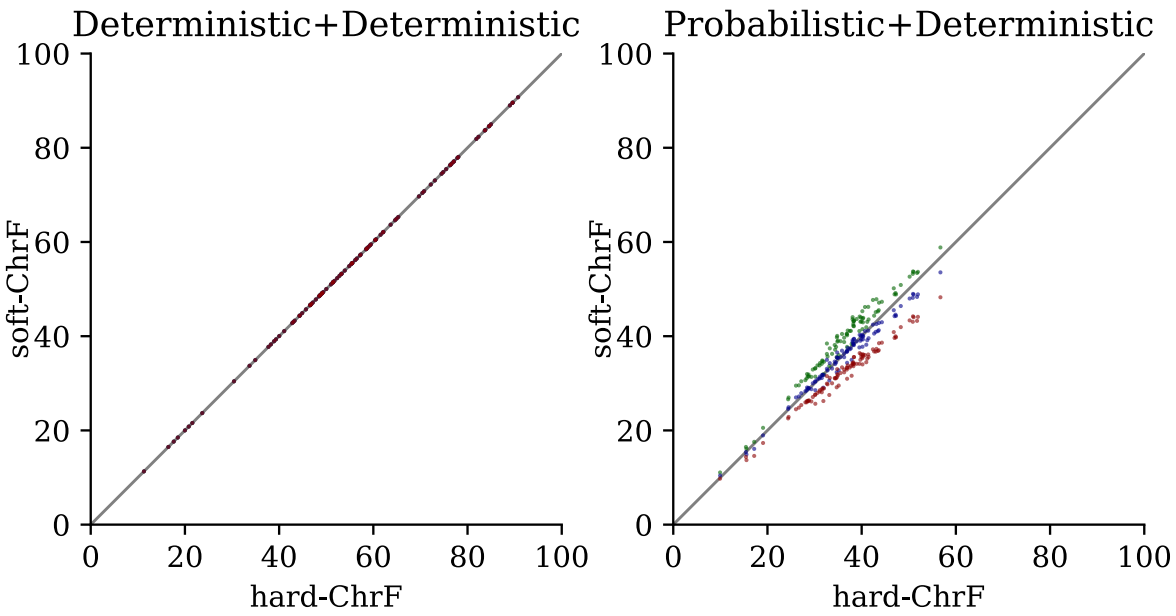

Figure 1: Soft-ChrF (upper, center, lower) against hard-ChrF on natural text from WMT26. See extended results in Figure 2.

| | $\mathbf{L_1}$ | $\boldsymbol{\tau_g}$ | $\boldsymbol{\tau_i}$ |
|---|---|---|---|
| Soft ChrF (upper) | 2.55 ±0.20 | 0.91 | 0.91 ±0.02 |
| Soft ChrF (center) | 0.76 ±0.11 | 0.91 | 0.91 ±0.02 |
| Soft ChrF (lower) | 3.40 ±0.18 | 0.90 | 0.91 ±0.02 |
| Soft BLEU (upper) | 2.95 ±0.28 | 0.92 | 0.92 ±0.01 |
| Soft BLEU (center) | 0.95 ±0.13 | 0.93 | 0.93 ±0.01 |
| Soft BLEU (lower) | 4.05 ±0.22 | 0.94 | 0.93 ±0.01 |
| BLEU (Zhukov et al., 2018) | 9.87 ±0.51 | 0.87 | 0.87 ±0.02 |
| BLEU (Casas et al., 2018) | 10.61 ±0.51 | 0.83 | 0.88 ±0.02 |
| BLEU (Wang et al., 2019) | 2.45 ±0.15 | 0.93 | 0.93 ±0.01 |
| Soft ROUGE (upper) | 5.23 ±0.29 | 0.90 | 0.92 ±0.01 |
| Soft ROUGE (center) | 1.09 ±0.15 | 0.93 | 0.92 ±0.01 |
| Soft ROUGE (lower) | 6.06 ±0.37 | 0.87 | 0.91 ±0.01 |

Table 1: Performance of soft metric approximations (upper, center, lower bounds) and baseline continuous BLEU variants compared to expected hard metrics. Metrics are evaluated on Mean Absolute Error ($L_1$), global Kendall tau ($\tau_g$), and item-level Kendall tau ($\tau_i$). The ± shows 95% confidence interval based on t-distribution. See extended results in Table 4.

Because REINFORCE is unbiased, we use a 100k-sample REINFORCE estimate as the reference gradient (any sampling noise only penalizes other methods, including ours). Against this reference, we measure CPU runtime, $L_2$ distance (magnitude), cosine similarity (direction), and Kendall's $\tau$ rank correlation across vocabulary entries.

Table 2 shows that our soft metrics yield highly accurate gradients, matching the 10k-sample REINFORCE estimator while executing 100× faster. While baseline BLEU variants by Zhukov et al. (2018) and Casas et al. (2018) fail at score prediction in Table 4, they achieve strong gradient direction alignment in Table 2. This occurs because their unclipped cross-matching forms an unconstrained monotonic objective that directly pushes candidate tokens toward reference tokens. In contrast, soft metrics accurately clip duplicate matches to reflect true scores, but this clipping introduces flat saturation regions on continuous distributions where the gradient vanishes.

| **ChrF** | $\mathbf{L_2}$ | **cos** | $\boldsymbol{\tau}$ | **time (s)** |
|---|---|---|---|---|
| Soft (upper) | 0.0015 ±0.0003 | 0.83 ±0.03 | 0.72 ±0.04 | 0.31 ±0.31 |
| Soft (center) | 0.0011 ±0.0002 | 0.87 ±0.03 | 0.73 ±0.04 | 0.16 ±0.05 |
| Soft (lower) | 0.0008 ±0.0001 | 0.91 ±0.03 | 0.74 ±0.04 | 0.14 ±0.04 |
| REINFORCE ×100 | 0.0091 ±0.0018 | 0.18 ±0.05 | 0.07 ±0.02 | 1.10 ±0.35 |
| REINFORCE ×1k | 0.0029 ±0.0005 | 0.52 ±0.10 | 0.22 ±0.05 | 11.07 ±3.40 |
| REINFORCE ×10k | 0.0010 ±0.0002 | 0.86 ±0.04 | 0.49 ±0.08 | 109.0 ±33.2 |
| Finite Differences ×1 | 0.0444 ±0.0085 | 0.03 ±0.01 | 0.03 ±0.01 | 259.0 ±141.2 |

Table 2: Gradient estimation accuracy ($L_2$ distance, cosine similarity, and Kendall's $\tau$) and CPU compute time, evaluated against a 100k-sample REINFORCE gold standard. The ± shows 95% confidence interval based on t-distribution. Extended results in Table 5.

### 4.3 Applications

We evaluate soft metrics in several practical settings. We analyse if soft metric gradients can optimize towards a metric, if they can improve the training loss in machine translation, and if they can be used to locate translation errors. We compare the soft metrics to REINFORCE (Williams, 1992) and to the differentiable BLEU losses (Zhukov et al., 2018; Casas et al., 2018; Wang et al., 2019). Results across all experiments are in Table 3.

**Direct Metric Optimization.** We replicate a task by Zhukov et al. (2018) and Casas et al. (2018): starting from a random distribution at each position, find the reference using loss gradients. We pick reference texts and run the task with outputs of similar lengths. We evaluate the most likely string after 500 steps. Soft ChrF and soft BLEU with the upper bound reach the reference most closely, ahead of REINFORCE and the differentiable BLEU, at a fraction of the time (Table 6).

**Training a Machine Translation Model.** We train a small Transformer, which we pretrain with cross-entropy and then continue training with an auxiliary metric loss.[3] Adding soft ChrF or soft BLEU to cross-entropy training gives gains similar to sampling-based training with REINFORCE, while being 5 to 50× faster. They are also on par with Zhukov et al. (2018) but better than Casas et al. (2018) and Wang et al. (2019). Soft ROUGE, whose unigram matching ignores word order, does not help either. With more segments, however, most gains disappear (Table 6).

[3] Training a model with a subword-level tokenizer with soft ChrF requires subword-character conversion. We provide algorithms to do this in Appendix D.

| | **Direct Opt.** | **Training** | **Locating** |
|---|---|---|---|
| | ChrF | ChrF gain | MRR |
| **ChrF** | | | |
| Soft (upper) | 59.6 ±0.3 | 1.43 ±0.73 | 0.63 ±0.07 |
| Soft (center) | 51.8 ±0.3 | 1.05 ±0.57 | 0.62 ±0.07 |
| Soft (lower) | 47.2 ±0.3 | 1.21 ±0.48 | 0.60 ±0.07 |
| REINFORCE ×100 | 45.9 ±0.5 | 0.91 ±0.33 | 0.24 ±0.06 |
| REINFORCE ×1k | 50.9 ±0.4 | 1.07 ±0.25 | 0.22 ±0.06 |
| **BLEU** | | | |
| Soft (upper) | 83.3 ±0.5 | 1.46 ±0.51 | 0.64 ±0.07 |
| Soft (center) | 80.2 ±0.6 | 0.61 ±0.23 | 0.64 ±0.07 |
| Soft (lower) | 77.8 ±0.7 | 1.25 ±0.51 | 0.63 ±0.07 |
| Zhukov et al. (2018) | 80.0 ±0.6 | 1.49 ±0.56 | 0.20 ±0.06 |
| Casas et al. (2018) | 73.0 ±0.7 | −7.40 ±1.09 | 0.32 ±0.07 |
| Wang et al. (2019) | 79.3 ±0.6 | −1.16 ±0.53 | 0.18 ±0.05 |
| REINFORCE ×100 | 80.4 ±0.5 | 1.01 ±0.45 | 0.26 ±0.07 |
| REINFORCE ×1k | 81.2 ±0.6 | 1.11 ±0.65 | 0.27 ±0.07 |
| Random | | | 0.09 ±0.03 |

Table 3: Performance of soft metrics on three tasks: direct optimization, training a translation model, and locating translation errors, evaluated with hard ChrF and mean reciprocal rank. The ± shows the 95% confidence interval, or the standard deviation over three seeds for training. Full results in Table 6.

**Locating Translation Errors.** Unlike discrete metrics that yield a single sequence score, soft metrics expose token gradients and per-position match scores to pinpoint where a translation diverges from a reference. We replace a content word in WMT26 sources, translate with Gemma 3 1B (Gemma Team, 2025), keep the top tokens per position, and compute character losses against the original translation. We rank output words by gradient magnitude or by the unaggregated per-position soft match scores (unavailable to sampling methods). The per-position soft match scores locate errors best, ahead of all gradient methods including REINFORCE.

## 5 Conclusion

In this work, we introduced soft-ChrF, soft-BLEU, and soft-ROUGE, fully differentiable close approximations of discrete surface-level metrics. They enable more direct optimization and signal propagation, are compatible with PyTorch, and are easily accessible (`pip install soft-metrics`) with example usage in Appendix A.

## Limitations

The soft metrics provide fast and differentiable score estimates, but they inherit all of the limitations of string-based metrics, such as poor correlation with human judgment when valid outputs differ lexically from the reference (Lavie et al., 2026). When a soft metric is used in training, models should therefore be evaluated with an independent metric (e.g. a neural evaluator) or human judgment.

## Ethics and AI Statement

AI tools were used in code implementation. The authors take full responsibility for all parts of the paper and code.

# A Package Usage

The soft metrics code can be installed from PyPI `pip install soft-metrics` and used with PyTorch:

```python
import soft_metrics
import torch

hyp_str = "The agile brownish foxie."
ref_str = "The quick brown fox."
vocab = sorted(set(hyp_str + ref_str))
hyp_p = soft_metrics.str_to_tensor(hyp_str, vocab)
ref_p = soft_metrics.str_to_tensor(ref_str, vocab)

# 0.3652
# choose approx="upper", "lower", or "center"
# default is "center"
soft_metrics.soft_chrf(hyp_p, ref_p)
# 0.3652
soft_metrics.hard_chrf(hyp_str, ref_str)

# add probabilistic noise
hyp_p += torch.rand_like(hyp_p) / 50
hyp_p = hyp_p / hyp_p.sum(dim=1, keepdim=True)
ref_p += torch.rand_like(ref_p) / 50
ref_p = ref_p / ref_p.sum(dim=1, keepdim=True)

# 0.1880
soft_metrics.soft_chrf(hyp_p, ref_p)
# 0.2094
soft_metrics.hard_chrf_expected(hyp_p, ref_p)
```

# B Proofs

For brevity, in the proofs sections we abbreviate $c \overset{\text{def}}{=} \text{count}$ and $c' \overset{\text{def}}{=} \text{count}'$.

**Theorem 1:** The upper soft metric estimate is never lower than the expected hard metric, both in deterministic and probabilistic cases. Formally, for $f$ any of ChrF, BLEU, or ROUGE:

$$\forall \vec{h}, \vec{r} : f_{\text{soft}}^{\text{upper}}\left(\vec{h}, \vec{r}\right) \geq \mathbb{E}_{\substack{h \sim \vec{h} \\ r \sim \vec{r}}}[f_{\text{hard}}(h, r)]$$

**Proof**: By definition, the hard match is a sum over all $n$-grams:

$$\underset{\text{hard},n}{\text{match}}(h, r) = \sum_{g \in V^n} \min(c(g, h), c(g, r)) \tag{12}$$

Because the pairwise minimum $\min(\cdot, \cdot)$ is jointly concave, taking the expectation over $h \sim \vec{h}$ and $r \sim \vec{r}$ and applying Jensen's inequality term by term gives:

$$\begin{aligned}
\mathbb{E}_{\substack{h \sim \vec{h} \\ r \sim \vec{r}}}\left[\underset{\text{hard},n}{\text{match}}(h, r)\right] &= \sum_{g \in V^n} \mathbb{E}_{\substack{h \sim \vec{h} \\ r \sim \vec{r}}}[\min(c(g, h), c(g, r))] \\
&\leq \sum_{g \in V^n} \min(c'(g, h), c'(g, r)) \\
&= \overset{\text{upper}}{\underset{\text{soft},n}{\text{match}}}\left(\vec{h}, \vec{r}\right).
\end{aligned} \tag{13}$$

Each metric $f$ is a function of the matches of all orders $n = 1, ..., N$. Since each $f$ is concave in the matches, Jensen's inequality gives

$$\begin{aligned}
\underset{\substack{h \sim \vec{h} \\ r \sim \vec{r}}}{\mathbb{E}}[f_{\text{hard}}(h, r)] &= \underset{\substack{h \sim \vec{h} \\ r \sim \vec{r}}}{\mathbb{E}}\left[f\left(\underset{\text{hard},1}{\text{match}}, ..., \underset{\text{hard},N}{\text{match}}\right)\right] \\
&\leq f\left(\underset{\substack{h \sim \vec{h} \\ r \sim \vec{r}}}{\mathbb{E}}\left[\underset{\text{hard},1}{\text{match}}\right], ..., \underset{\substack{h \sim \vec{h} \\ r \sim \vec{r}}}{\mathbb{E}}\left[\underset{\text{hard},N}{\text{match}}\right]\right)
\end{aligned} \tag{14}$$

and since each $f$ is also non-decreasing in every match term, substituting our upper bound for the expected matches gives:

$$\begin{aligned}
\underset{\substack{h \sim \vec{h} \\ r \sim \vec{r}}}{\mathbb{E}}[f_{\text{hard}}(h, r)] &\leq f\left(\overset{\text{upper}}{\underset{\text{soft},1}{\text{match}}}\left(\vec{h}, \vec{r}\right), ..., \overset{\text{upper}}{\underset{\text{soft},N}{\text{match}}}\left(\vec{h}, \vec{r}\right)\right) \\
&= f_{\text{soft}}^{\text{upper}}\left(\vec{h}, \vec{r}\right)
\end{aligned} \tag{15}$$

■

**Theorem 2:** The lower soft match estimate is never higher than the expected hard match, both in deterministic and probabilistic cases. Formally, for every $n$-gram order $n$:

$$\forall \vec{h}, \vec{r} : \text{match}_{\text{soft},n}^{\text{lower}}\left(\vec{h}, \vec{r}\right) \leq \mathbb{E}_{\substack{h \sim \vec{h} \\ r \sim \vec{r}}}\left[\text{match}_{\text{hard},n}(h, r)\right]$$

The ROUGE score is linear in the hard match, so the same bound holds. Formally, for $f$ ROUGE:

$$\forall \vec{h}, \vec{r} : f_{\text{soft}}^{\text{lower}}\left(\vec{h}, \vec{r}\right) \leq \mathbb{E}_{\substack{h \sim \vec{h} \\ r \sim \vec{r}}}[f_{\text{hard}}(h, r)]$$

**Proof**: As in the proof of Theorem 1, the hard match is a sum over all $n$-grams $g$. Let $g$ be a fixed $n$-gram. Then using the identity $\min(a, b) = \frac{1}{2}(a + b - |a - b|)$, we have

$$\begin{aligned}
&\underset{\substack{h \sim \vec{h} \\ r \sim \vec{r}}}{\mathbb{E}}[\min(c(g, h), c(g, r))] = \\
&\quad \frac{1}{2}\left(c'(g, h) + c'(g, r) - \underset{\substack{h \sim \vec{h} \\ r \sim \vec{r}}}{\mathbb{E}}[|c(g, h) - c(g, r)|]\right)
\end{aligned} \tag{16}$$

We can rewrite the last term (using the positive square root) as

$$\underset{\substack{h \sim \vec{h} \\ r \sim \vec{r}}}{\mathbb{E}}[|c(g, h) - c(g, r)|] = \mathbb{E}_{\substack{h \sim \vec{h} \\ r \sim \vec{r}}}\left[\sqrt{(c(g, h) - c(g, r))^2}\right] \tag{17}$$

And since square root is a concave function, Jensen's inequality gives

$$\underset{\substack{h \sim \vec{h} \\ r \sim \vec{r}}}{\mathbb{E}}[|c(g, h) - c(g, r)|] \leq \sqrt{\underset{\substack{h \sim \vec{h} \\ r \sim \vec{r}}}{\mathbb{E}}[(c(g, h) - c(g, r))^2]} \tag{18}$$

which by the definition of variance, $\text{Var}(X) = \mathbb{E}(X^2) - (\mathbb{E}(X))^2$, with $X = c(g, h) - c(g, r)$ is

$$\begin{aligned}
&\sqrt{\underset{\substack{h \sim \vec{h} \\ r \sim \vec{r}}}{\mathbb{E}}[(c(g, h) - c(g, r))^2]} \\
&\quad = \sqrt{\left(c'(g, h) - c'(g, r)\right)^2 + \text{Var}[c(g, h) - c(g, r)]} \\
&\quad = \sqrt{\left(c'(g, h) - c'(g, r)\right)^2 + \sigma_h^2(g) + \sigma_r^2(g)}
\end{aligned} \tag{19}$$

The last step holds because $h$ and $r$ are sampled independently. Therefore, we have

$$\begin{aligned}
\underset{\substack{h \sim \vec{h} \\ r \sim \vec{r}}}{\mathbb{E}}[\min(c(g, h), c(g, r))] \geq \frac{1}{2}\Bigg(&c'(g, h) + c'(g, r) \\
&- \sqrt{\left(c'(g, h) - c'(g, r)\right)^2 + \sigma_h^2(g) + \sigma_r^2(g)}\Bigg)
\end{aligned} \tag{20}$$

The left side is never negative, so it is also at least $c^{\text{lower}}(g)$. Summing over all $n$-grams $g$ gives

$$\mathbb{E}_{\substack{h\sim\vec{h}\\ r\sim\vec{r}}}\left[\underset{\text{hard},n}{\text{match}}(h, r)\right] \geq \sum_{g\in V^n} c^{\text{lower}}(g) = \overset{\text{lower}}{\underset{\text{soft},n}{\text{match}}}\left(\vec{h}, \vec{r}\right) \tag{21}$$

The ROUGE score is linear in the hard matches, so the same bound holds. Note, that the other metrics are concave in the matches so Jensen's inequality does not give the desired bound. ■

**Theorem 3:** In the probabilistic case, where both $\vec{h}$ and $\vec{r}$ contain distributions, the upper soft metrics can be an arbitrary overestimate of their hard counterparts. Formally, for $f$ being any of ChrF, BLEU, or ROUGE:

$$\forall \varepsilon < 1\ \exists \vec{h}, \vec{r} : f^{\text{upper}}_{\text{soft}}\left(\vec{h}, \vec{r}\right) - \mathbb{E}_{\substack{h\sim\vec{h}\\ r\sim\vec{r}}}[f_{\text{hard}}(h, r)] \geq \varepsilon$$

**Proof**: Let $\vec{r}$ and $\vec{h}$ both distribute the probability uniformly over the vocabulary at every position:

$$\begin{aligned} &\forall i, \forall a \in V : \vec{h}_i(a) = \vec{r}_i(a) = \frac{1}{|V|} \\ &|\vec{h}| = |\vec{r}| = L \end{aligned} \tag{22}$$

Then every $n$-gram $g$ has the same expected count in the hypothesis and in the reference, so $c'(g, h) = c'(g, r)$. Therefore, the upper soft match is

$$\overset{\text{upper}}{\underset{\text{soft},n}{\text{match}}}\left(\vec{h}, \vec{r}\right) = \sum_{g\in V^n} c'(g, h) = L - n + 1 \tag{23}$$

because the expected counts of all $n$-grams sum to the total number of $n$-grams in the sequence. This gives $\text{Prec}_n = \text{Recall}_n = 1$ for all $n$, and therefore a soft upper score of $f^{\text{upper}}_{\text{soft}} = 1$, for all metrics $f$ of ChrF, BLEU, and ROUGE.

Conversely, a sampled hypothesis token equals a sampled reference token with probability $\frac{1}{|V|}$. There are $L^2$ such pairs, so the probability that $h$ and $r$ share any token is at most $\frac{L^2}{|V|}$. If they share no token, all hard matches and therefore all hard metrics are 0, and the hard metrics are never above 1. The expected hard score is therefore at most $\frac{L^2}{|V|}$. As $|V| \to \infty$, the expected hard scores converge to 0. ■

**Theorem 4:** The error is bounded when the reference $r$ is fixed. For every order $n$, a constant fraction of the upper soft match is a lower bound on the expected hard match:

$$\mathbb{E}_{h\sim\vec{h}}\left[\text{match}_{\text{hard},n}(h, r)\right] \geq \left(1 - e^{-\frac{1}{n}}\right) \cdot \text{match}^{\text{upper}}_{\text{soft},n}\left(\vec{h}, r\right)$$

**Proof**: Let $g$ be an $n$-gram of $r$, so $c(g, r) \geq 1$ and $c'(g, r) = c(g, r)$. It suffices to show that

$$\begin{aligned} &\mathbb{E}_{h\sim\vec{h}}[\min(c(g, h), c(g, r))] \geq \\ &\qquad \left(1 - e^{-\frac{1}{n}}\right) \min(c'(g, h), c(g, r)), \end{aligned} \tag{24}$$

because summing over the $n$-grams of $r$ gives the expected hard match on the left and the upper soft match on the right.

Let $I_j$ be the indicator that $g$ occurs at position $j$ of $h$, and let $p_j = \mathbb{E}_{h\sim\vec{h}}\left[I_j\right]$, so that $c(g, h) = \sum_j I_j$ and $c'(g, h) = \sum_j p_j$. For $s \in \{0, ..., n - 1\}$, let $X_s$ be the sum of the $I_j$ with $j \equiv s \pmod{n}$, and $\mu_s = \mathbb{E}_{h\sim\vec{h}}[X_s]$. Since $\sum_s \mu_s = c'(g, h)$, we can choose $s$ with $\mu_s \geq c'\frac{g,h}{n}$. The indicators in $X_s$ correspond to disjoint positions of $h$ and are therefore independent.

For every integer $x \geq 0$, Bernoulli's inequality gives $\left(1 - \frac{1}{c(g,r)}\right)^x \geq \max\left(0, 1 - \frac{x}{c(g,r)}\right)$, and hence

$$\min(x, c(g, r)) \geq c(g, r)\left(1 - \left(1 - \frac{1}{c(g, r)}\right)^x\right). \tag{25}$$

We apply this with $x = X_s \leq c(g, h)$. By independence, $\mathbb{E}_{h\sim\vec{h}}\left[\left(1 - \frac{1}{c(g,r)}\right)^{X_s}\right] = \prod_{j\equiv s}\left(1 - \frac{p_j}{c(g,r)}\right)$, and $1 - y \leq e^{-y}$, so

$$\begin{aligned} &\mathbb{E}_{h\sim\vec{h}}[\min(c(g, h), c(g, r))] \\ &\qquad \geq c(g, r)\left(1 - \prod_{j\equiv s}\left(1 - \frac{p_j}{c(g, r)}\right)\right) \\ &\qquad \geq c(g, r)\left(1 - e^{-\frac{\mu_s}{c(g,r)}}\right) \\ &\qquad \geq c(g, r)\left(1 - e^{-c'\frac{g,h}{nc(g,r)}}\right). \end{aligned} \tag{26}$$

Finally, $1 - e^{-\frac{t}{n}}$ is concave and increasing in $t$ and vanishes at $t = 0$, so it is at least $\left(1 - e^{-\frac{1}{n}}\right)\min(t, 1)$ for all $t \geq 0$. With $t = c'\frac{g,h}{c(g,r)}$, the right side is at least $\left(1 - e^{-\frac{1}{n}}\right)\min(c'(g, h), c(g, r))$. ■

**Theorem 5:** When $h$ and $r$ are deterministic, so $\vec{h}$ and $\vec{r}$ one-hot encode discrete strings, the soft metrics are exactly equivalent to their hard counterparts:

$$\Pr\left(h \mid \vec{h}\right) = \Pr(r \mid \vec{r}) = 1 \Rightarrow f_{\text{soft}}\left(\vec{h}, \vec{r}\right) = f_{\text{hard}}(h, r)$$

**Proof**: When the probability distributions $\vec{h}_i$ and $\vec{r}_k$ are “one-hot encoded”, the counts are not random. Consequently, $c'(g, h) = c(g, h)$, $c'(g, r) = c(g, r)$, and $\sigma_h^2(g) = \sigma_r^2(g) = 0$ for every $n$-gram $g$. Both the upper and the lower estimate then reduce to $\min(c(g, h), c(g, r))$, and summing over all $n$-grams gives the hard match: $\underset{\text{soft},n}{\text{match}}\left(\vec{h}, \vec{r}\right) = \underset{\text{hard},n}{\text{match}}(h, r)$. And this equality directly implies $f_{\text{soft}}\left(\vec{h}, \vec{r}\right) = f_{\text{hard}}(h, r)$ for all metrics $f$ of ChrF, BLEU, and ROUGE.

# C Extended Results

For brevity, we include only the main results in the main portion of the paper. Here we extend Figure 1→Figure 2, Table 1→Table 4, Table 2→Table 5, and Table 3→Table 6.

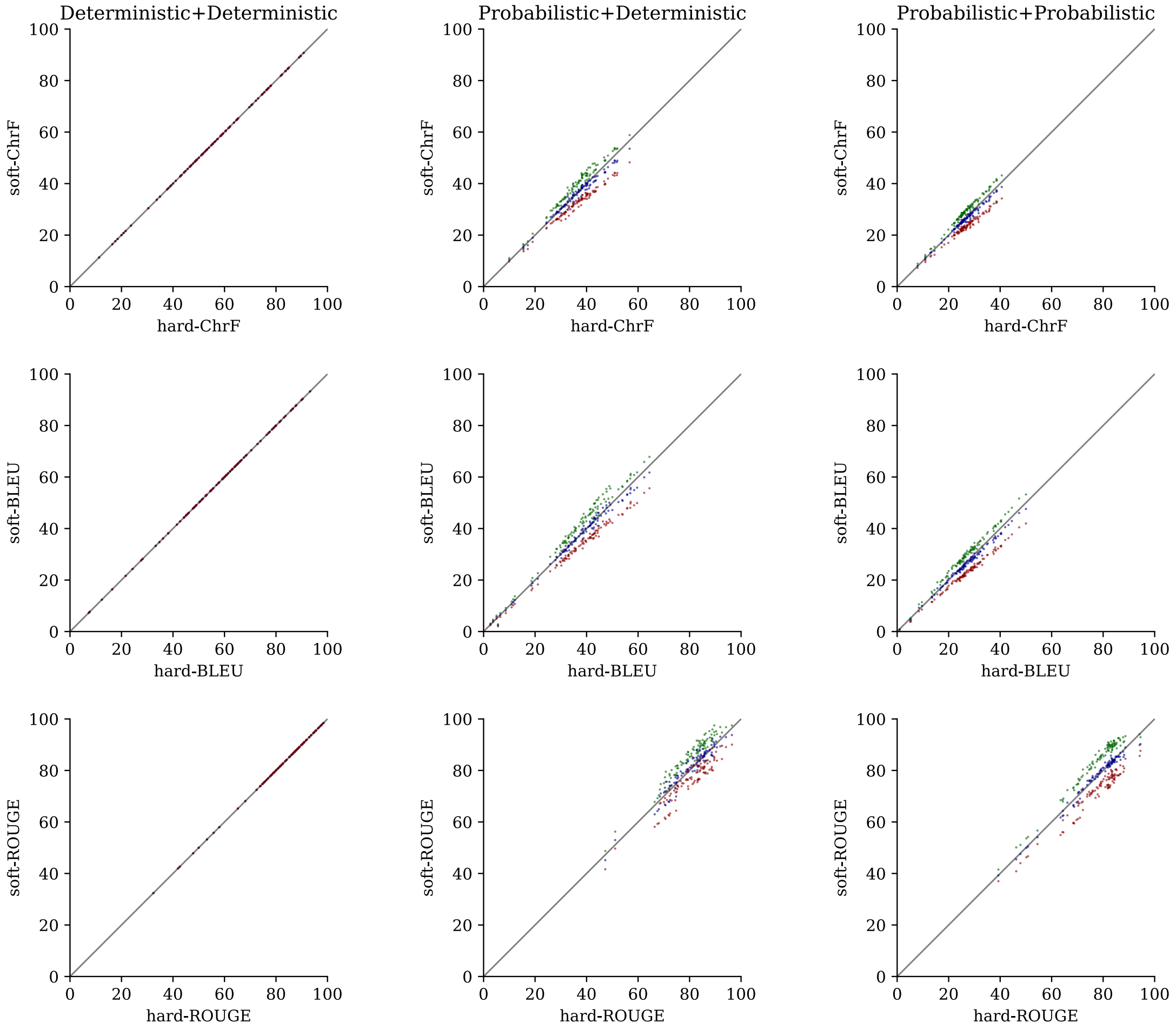

Figure 2: Soft (upper, center, lower) and hard versions of ChrF, BLEU, and ROUGE on natural text from WMT26. This figure extends Figure 1.

| | **Deterministic+Deterministic** | | | **Probabilistic+Deterministic** | | | **Probabilistic+Probabilistic** | | |
| --- | --- | --- | --- | --- | --- | --- | --- | --- | --- |
| | $\mathbf{L_1}$ | $\boldsymbol{\tau}_\mathbf{g}$ | $\boldsymbol{\tau}_\mathbf{i}$ | $\mathbf{L_1}$ | $\boldsymbol{\tau}_\mathbf{g}$ | $\boldsymbol{\tau}_\mathbf{i}$ | $\mathbf{L_1}$ | $\boldsymbol{\tau}_\mathbf{g}$ | $\boldsymbol{\tau}_\mathbf{i}$ |
| Soft ChrF (upper) | 0.00 ±0.00 | 1.00 | 1.00 ±0.00 | 0.94 ±0.04 | 0.97 | 0.95 ±0.01 | 2.55 ±0.20 | 0.91 | 0.91 ±0.02 |
| Soft ChrF (center) | 0.00 ±0.00 | 1.00 | 1.00 ±0.00 | 1.52 ±0.10 | 0.97 | 0.95 ±0.01 | 0.76 ±0.11 | 0.91 | 0.91 ±0.02 |
| Soft ChrF (lower) | 0.00 ±0.00 | 1.00 | 1.00 ±0.00 | 3.97 ±0.21 | 0.95 | 0.95 ±0.01 | 3.40 ±0.18 | 0.90 | 0.91 ±0.02 |
| Soft BLEU (upper) | 0.00 ±0.00 | 1.00 | 1.00 ±0.00 | 1.12 ±0.06 | 0.97 | 0.95 ±0.01 | 2.95 ±0.28 | 0.92 | 0.92 ±0.01 |
| Soft BLEU (center) | 0.00 ±0.00 | 1.00 | 1.00 ±0.00 | 1.83 ±0.11 | 0.97 | 0.95 ±0.01 | 0.95 ±0.13 | 0.93 | 0.93 ±0.01 |
| Soft BLEU (lower) | 0.00 ±0.00 | 1.00 | 1.00 ±0.00 | 4.79 ±0.22 | 0.96 | 0.95 ±0.01 | 4.05 ±0.22 | 0.94 | 0.93 ±0.01 |
| BLEU (Zhukov et al., 2018) | 1.50 ±0.39 | 0.92 | 0.92 ±0.02 | 1.30 ±0.23 | 0.91 | 0.89 ±0.02 | 9.87 ±0.51 | 0.87 | 0.87 ±0.02 |
| BLEU (Casas et al., 2018) | 0.02 ±0.02 | 1.00 | 1.00 ±0.00 | 16.96 ±0.78 | 0.80 | 0.84 ±0.03 | 10.61 ±0.51 | 0.83 | 0.88 ±0.02 |
| BLEU (Wang et al., 2019) | 3.41 ±0.17 | 0.98 | 0.97 ±0.01 | 4.79 ±0.09 | 0.97 | 0.95 ±0.01 | 2.45 ±0.15 | 0.93 | 0.93 ±0.01 |
| Soft ROUGE (upper) | 0.00 ±0.00 | 1.00 | 0.99 ±0.00 | 2.57 ±0.18 | 0.94 | 0.96 ±0.01 | 5.23 ±0.29 | 0.90 | 0.92 ±0.01 |
| Soft ROUGE (center) | 0.00 ±0.00 | 1.00 | 0.98 ±0.00 | 0.36 ±0.03 | 0.98 | 0.97 ±0.01 | 1.09 ±0.15 | 0.93 | 0.92 ±0.01 |
| Soft ROUGE (lower) | 0.00 ±0.00 | 1.00 | 0.98 ±0.00 | 3.18 ±0.18 | 0.94 | 0.97 ±0.01 | 6.06 ±0.37 | 0.87 | 0.91 ±0.01 |

Table 4: Performance of soft metric approximations (upper, center, lower bounds) and baseline continuous BLEU variants compared to expected hard metrics. Metrics are evaluated on Mean Absolute Error ($L_1$), global Kendall tau ($\tau_g$), and item-level Kendall tau ($\tau_i$) across deterministic and probabilistic distributions. The ± shows 95% confidence interval based on t-distribution.

| **ChrF** | **$L_2$** | **cos** | **$\tau$** | **time (s)** |
| --- | --- | --- | --- | --- |
| Soft (upper) | 0.0015 ±0.0003 | 0.83 ±0.03 | 0.72 ±0.04 | 0.31 ±0.31 |
| Soft (center) | 0.0011 ±0.0002 | 0.87 ±0.03 | 0.73 ±0.04 | 0.16 ±0.05 |
| Soft (lower) | 0.0008 ±0.0001 | 0.91 ±0.03 | 0.74 ±0.04 | 0.14 ±0.04 |
| REINFORCE ×100 | 0.0091 ±0.0018 | 0.18 ±0.05 | 0.07 ±0.02 | 1.10 ±0.35 |
| REINFORCE ×1k | 0.0029 ±0.0005 | 0.52 ±0.10 | 0.22 ±0.05 | 11.07 ±3.40 |
| REINFORCE ×10k | 0.0010 ±0.0002 | 0.86 ±0.04 | 0.49 ±0.08 | 109.0 ±33.2 |
| Finite Differences ×1 | 0.0444 ±0.0085 | 0.03 ±0.01 | 0.03 ±0.01 | 259.0 ±141.2 |
| **BLEU** | **$L_2$** | **cos** | **$\tau$** | **time (s)** |
| Soft (upper) | 0.0009 ±0.0008 | 0.81 ±0.04 | 0.60 ±0.10 | 0.18 ±0.38 |
| Soft (center) | 0.0009 ±0.0007 | 0.81 ±0.04 | 0.59 ±0.10 | 0.02 ±0.00 |
| Soft (lower) | 0.0009 ±0.0007 | 0.80 ±0.04 | 0.59 ±0.10 | 0.01 ±0.00 |
| Zhukov et al. (2018) | 0.0009 ±0.0008 | 0.79 ±0.04 | 0.59 ±0.10 | 0.01 ±0.01 |
| Casas et al. (2018) | 0.0015 ±0.0016 | 0.53 ±0.21 | 0.45 ±0.12 | 0.01 ±0.00 |
| Wang et al. (2019) | 0.0010 ±0.0008 | 0.79 ±0.04 | 0.55 ±0.15 | 0.01 ±0.00 |
| REINFORCE ×100 | 0.0040 ±0.0014 | 0.33 ±0.19 | 0.13 ±0.09 | 0.06 ±0.02 |
| REINFORCE ×1k | 0.0014 ±0.0006 | 0.59 ±0.19 | 0.31 ±0.18 | 0.64 ±0.23 |
| REINFORCE ×10k | 0.0004 ±0.0001 | 0.87 ±0.09 | 0.52 ±0.18 | 6.60 ±2.50 |
| Finite Differences ×1 | 0.0196 ±0.0055 | 0.08 ±0.06 | 0.06 ±0.05 | 5.80 ±4.53 |
| **ROUGE** | **$L_2$** | **cos** | **$\tau$** | **time (s)** |
| Soft (upper) | 0.0118 ±0.0050 | 0.90 ±0.06 | 0.81 ±0.05 | 0.01 ±0.00 |
| Soft (center) | 0.0054 ±0.0022 | 0.95 ±0.03 | 0.85 ±0.04 | 0.01 ±0.00 |
| Soft (lower) | 0.0030 ±0.0013 | 0.99 ±0.00 | 0.91 ±0.03 | 0.00 ±0.00 |
| REINFORCE ×100 | 0.0328 ±0.0056 | 0.41 ±0.16 | 0.23 ±0.14 | 0.04 ±0.01 |
| REINFORCE ×1k | 0.0100 ±0.0017 | 0.76 ±0.11 | 0.46 ±0.14 | 0.34 ±0.13 |
| REINFORCE ×10k | 0.0034 ±0.0006 | 0.95 ±0.03 | 0.75 ±0.09 | 3.73 ±1.46 |
| Finite Differences ×1 | 0.1558 ±0.0405 | 0.09 ±0.05 | 0.09 ±0.07 | 4.37 ±3.50 |

Table 5: Gradient estimation accuracy ($L_2$ distance, cosine similarity, and Kendall's $\tau$) and CPU compute time, evaluated against a 100k-sample REINFORCE gold standard. The ± shows 95% confidence interval based on t-distribution. Our analytical soft approximations achieve high gradient accuracy while executing faster than other estimators of comparable quality.

## D From Tokens to Characters

Many autoregressive models emit output distributions over subwords $P_t(v \mid v_{<\mathrm{t}})$, whereas our metrics require unconditional character distributions $Q_j(c)$. We can first estimate unconditional token distributions $P_t(v)$ using Monte Carlo or importance sampling (Boyd et al., 2022). In this section, we provide algorithms to efficiently construct $Q_j(c)$ from $P_t(v)$.

**Problem.** Given a sequence of probabilities $P_t(v)$ of subword tokens $v \in \mathcal{V}$ at position $t$ and corresponding mapping function to the character sequence $\varphi(v) = \langle c_1, c_2, ..., c_{|\varphi(v)|} \rangle$ where $c_i \in \mathcal{C}$ of size $C = |\mathcal{C}|$, the objective is to obtain an approximate character-level distribution $Q_j(c)$. For example, suppose we have the following token-level distribution:

| | | | | |
| --- | --- | --- | --- | --- |
| 80% *the* | 40% *quick* | 75% *brown* | 50% *fox* | |
| 20% *a* | 35% *agile* | 15% *red* | 30% *foxie* | |
| | 15% *smart* | 10% *white* | 10% *dog* | ... |
| | 10% *lazy* | | 10% *sheep* | |

We can naively enumerate all possible token sequences, roll out the characters of each token, and compute the character distribution at each step:

| | | | | | | | | | | | | | | | | | | | |
| --- | --- | --- | --- | --- | --- | --- | --- | --- | --- | --- | --- | --- | --- | --- | --- | --- | --- | --- | --- |
| *a* | *a* | *a* | *a* | *a* | *a* | *c* | *t* | *e* | *t* | *e* | *t* | *h* | *e* | *$* | *$* | *$* | *$* | *$* | |
| *t* | *h* | *e* | *q* | *u* | *t* | *l* | *h* | *i* | *h* | *i* | *e* | *e* | *g* | *h* | *e* | *e* | *e* | | |
| | *q* | *u* | *i* | *c* | *e* | *r* | *e* | *r* | *e* | *o* | *s* | *o* | *s* | *e* | *i* | *i* | *p* | | |
| | *l* | *g* | *l* | *g* | *i* | *y* | *k* | *b* | *r* | *w* | *o* | *n* | *o* | *i* | *g* | | | | ... |
| | *s* | *m* | *s* | *l* | *k* | *b* | *r* | *o* | *o* | *n* | *w* | *f* | *d* | *o* | *x* | | | | |
| | | | *z* | *m* | *z* | *w* | *b* | *w* | *w* | *d* | *n* | *x* | *f* | *x* | *p* | | | | |
| | | | | *r* | *b* | | *o* | *d* | *n* | *f* | *d* | | *x* | | | | | | |
| | | | | *y* | | | | | *d* | | *f* | | | | | | | | |
| | | | | | | | | | *f* | | *x* | | | | | | | | |

That is, we compute:

$$Q_j(c) = \frac{\sum_{\pi \in \mathcal{V}^*: \varphi(\pi)_j = c} P(\pi)}{\sum_{\pi \in \mathcal{V}^*:\ |\varphi(\pi)| \geq j} P(\pi)} \tag{27}$$

This is intractable since enumerating all sequences requires complexity $\mathcal{O}(V^L)$ where $L$ is the maximum token length of a sequence.

**Dynamic Programming ($Q^{\mathrm{E}}$).** In Algorithm 1, we apply a dynamic programming trick (Bellman, 1957). Since the probability of a token at a given step is independent of the particular trajectory chosen before it, we can collapse histories ending at the same character position, allowing us to accumulate character probability mass at a target position without enumerating all histories. This method finds the exact distributions while reducing the complexity to the $\mathcal{O}(VL^2m^2)$ where $m$ is the maximum length of the character sequence associated with a subword.

**Stochastic Estimation ($Q^S$).** In Algorithm 2, we further reduce this complexity by stochastically estimating $Q_j(c)$ given $K$ sampled sequences. The chosen samples provide us with token histories to follow. For each token in that token history, we use the full token distribution at that token position to construct character distributions over each of its character positions. This is done by aggregating probabilities of tokens that satisfy the character sequence prefix at each character position. This strategy allows us to use only $K$ samples of all exponential enumerated paths, while using information from the full token distributions locally per token to inform a character distribution at any step. It builds on the formulation of Vieira et al. (2025), who derive conditional next-character probabilities from token sequence probabilities, and the partial enumeration strategy in Pohl et al. (2025). While they sample tokenizations of a fixed string to estimate its probability, we sample token paths

| | **Direct Optimization** | | | | **Training MT Model** | | | | | | | | | | **Locating MT Errors** | | |
|---|---|---|---|---|---|---|---|---|---|---|---|---|---|---|---|---|---|
| | | | | | 10k | | | 20k | | | full | | | | Source | Output | |
| | **ChrF** | **BLEU** | **ROUGE** | **time (s)** | **ChrF** | **BLEU** | **ROUGE** | **ChrF** | **BLEU** | **ROUGE** | **ChrF** | **BLEU** | **ROUGE** | **s/step** | **grad** | **grad** | **match** |
| Soft ChrF (upper) | 59.6 ±0.3 | 3.2 ±0.2 | 28.1 ±1.4 | 2.80 ±0.15 | 0.75 ±0.60 | 0.11 ±0.06 | 0.58 ±0.47 | 1.43 ±0.73 | 0.06 ±0.15 | 1.34 ±0.60 | 0.34 ±0.54 | −0.14 ±0.38 | 0.11 ±0.54 | 0.061 ±0.004 | 0.19 ±0.05 | 0.29 ±0.06 | 0.63 ±0.07 |
| Soft ChrF (center) | 51.8 ±0.3 | 2.5 ±0.2 | 21.8 ±1.3 | 4.13 ±0.20 | 1.48 ±0.49 | 0.13 ±0.05 | 1.21 ±0.38 | 1.05 ±0.57 | 0.23 ±0.02 | 0.86 ±0.69 | −0.02 ±0.19 | −0.33 ±0.08 | −0.26 ±0.12 | 0.063 ±0.003 | 0.19 ±0.05 | 0.21 ±0.05 | 0.62 ±0.07 |
| Soft ChrF (lower) | 47.2 ±0.3 | 2.2 ±0.1 | 18.1 ±1.2 | 3.97 ±0.21 | 0.91 ±0.25 | 0.13 ±0.09 | 0.69 ±0.24 | 1.21 ±0.48 | 0.08 ±0.17 | 1.15 ±0.42 | 0.34 ±0.47 | −0.09 ±0.29 | 0.06 ±0.40 | 0.063 ±0.003 | 0.19 ±0.05 | 0.17 ±0.05 | 0.60 ±0.07 |
| REINFORCE ChrF ×100 | 45.9 ±0.5 | 2.2 ±0.2 | 17.6 ±1.2 | 45.74 ±2.78 | 2.10 ±0.22 | 0.12 ±0.16 | 1.42 ±0.24 | 0.91 ±0.33 | −0.14 ±0.21 | 1.10 ±0.30 | 0.06 ±0.36 | −0.34 ±0.20 | −0.11 ±0.14 | 0.356 ±0.015 | 0.18 ±0.05 | 0.24 ±0.06 | |
| REINFORCE ChrF ×1k | 50.9 ±0.4 | 2.5 ±0.2 | 21.6 ±1.3 | 436.6 ±29.3 | 1.94 ±0.77 | 0.11 ±0.05 | 1.36 ±0.52 | 1.07 ±0.25 | −0.07 ±0.09 | 1.04 ±0.21 | 0.12 ±0.44 | −0.31 ±0.27 | 0.01 ±0.24 | 3.247 ±0.138 | 0.14 ±0.04 | 0.22 ±0.06 | |
| Soft BLEU (upper) | 83.3 ±0.5 | 66.3 ±0.6 | 85.1 ±0.5 | 1.03 ±0.01 | 0.60 ±1.20 | 0.31 ±0.04 | 0.47 ±0.99 | 1.46 ±0.51 | 0.62 ±0.09 | 1.43 ±0.46 | 0.15 ±0.56 | 0.21 ±0.37 | 0.26 ±0.58 | 0.029 ±0.004 | 0.24 ±0.06 | 0.27 ±0.06 | 0.64 ±0.07 |
| Soft BLEU (center) | 80.2 ±0.6 | 60.9 ±0.6 | 82.1 ±0.6 | 1.64 ±0.02 | 0.93 ±0.79 | 0.31 ±0.05 | 0.79 ±0.63 | 0.61 ±0.23 | 0.42 ±0.24 | 0.60 ±0.35 | 0.10 ±0.72 | 0.19 ±0.47 | 0.16 ±0.74 | 0.029 ±0.003 | 0.23 ±0.06 | 0.21 ±0.06 | 0.64 ±0.07 |
| Soft BLEU (lower) | 77.8 ±0.7 | 58.5 ±0.6 | 79.4 ±0.6 | 1.50 ±0.01 | 0.73 ±0.97 | 0.31 ±0.02 | 0.40 ±1.01 | 1.25 ±0.51 | 0.51 ±0.13 | 1.22 ±0.39 | 0.10 ±0.58 | 0.17 ±0.34 | 0.23 ±0.57 | 0.029 ±0.002 | 0.22 ±0.05 | 0.16 ±0.05 | 0.63 ±0.07 |
| Zhukov et al. (2018) | 80.0 ±0.6 | 60.9 ±0.6 | 81.9 ±0.6 | 1.24 ±0.03 | 0.43 ±1.11 | 0.32 ±0.04 | 0.36 ±0.93 | 1.49 ±0.56 | 0.64 ±0.10 | 1.48 ±0.48 | −0.06 ±0.29 | 0.07 ±0.20 | −0.03 ±0.14 | 0.028 ±0.002 | 0.16 ±0.04 | 0.20 ±0.06 | |
| Casas et al. (2018) | 73.0 ±0.7 | 53.5 ±0.8 | 74.3 ±0.7 | 1.48 ±0.03 | −4.42 ±2.27 | −0.35 ±0.24 | −3.05 ±2.24 | −7.40 ±1.09 | −1.16 ±0.41 | −5.77 ±0.90 | −6.27 ±2.28 | −2.57 ±0.56 | −5.72 ±2.08 | 0.335 ±0.019 | 0.17 ±0.05 | 0.32 ±0.07 | |
| Wang et al. (2019) | 79.3 ±0.6 | 61.8 ±0.6 | 80.6 ±0.5 | 0.92 ±0.02 | −0.17 ±0.97 | 0.09 ±0.19 | 0.53 ±0.78 | −1.16 ±0.53 | −0.31 ±0.09 | −0.38 ±0.53 | −1.42 ±0.54 | −1.01 ±0.20 | −1.15 ±0.50 | 0.257 ±0.017 | 0.15 ±0.04 | 0.18 ±0.05 | |
| REINFORCE BLEU ×100 | 80.4 ±0.5 | 58.6 ±0.6 | 83.6 ±0.4 | 5.50 ±0.32 | 0.72 ±1.11 | 0.38 ±0.02 | 0.59 ±0.93 | 1.01 ±0.45 | 0.56 ±0.22 | 0.92 ±0.51 | 0.28 ±0.59 | 0.31 ±0.53 | 0.34 ±0.62 | 0.133 ±0.006 | 0.22 ±0.06 | 0.26 ±0.07 | |
| REINFORCE BLEU ×1k | 81.2 ±0.6 | 61.4 ±0.6 | 83.7 ±0.5 | 49.59 ±2.88 | 0.79 ±1.12 | 0.39 ±0.05 | 0.68 ±0.91 | 1.11 ±0.65 | 0.64 ±0.39 | 1.08 ±0.44 | 0.05 ±0.40 | 0.09 ±0.43 | 0.11 ±0.44 | 1.001 ±0.034 | 0.17 ±0.04 | 0.27 ±0.07 | |
| Soft ROUGE (upper) | 57.8 ±0.8 | 5.3 ±0.3 | 70.9 ±0.7 | 0.33 ±0.01 | −0.30 ±0.56 | 0.01 ±0.05 | −0.02 ±0.32 | −0.26 ±0.14 | −0.16 ±0.03 | 0.30 ±0.15 | −0.59 ±0.54 | −0.49 ±0.33 | −0.47 ±0.43 | 0.026 ±0.002 | 0.32 ±0.07 | 0.23 ±0.06 | 0.51 ±0.08 |
| Soft ROUGE (center) | 71.8 ±0.6 | 5.4 ±0.4 | 93.3 ±0.1 | 0.50 ±0.00 | −0.72 ±1.28 | 0.02 ±0.11 | −0.31 ±0.86 | −0.19 ±0.07 | −0.12 ±0.13 | 0.29 ±0.23 | −0.73 ±0.30 | −0.52 ±0.33 | −0.54 ±0.33 | 0.027 ±0.002 | 0.31 ±0.06 | 0.16 ±0.05 | 0.49 ±0.08 |
| Soft ROUGE (lower) | 71.6 ±0.7 | 5.4 ±0.3 | 93.2 ±0.1 | 0.47 ±0.00 | −0.40 ±0.97 | 0.11 ±0.04 | −0.10 ±0.75 | −0.01 ±0.13 | −0.03 ±0.06 | 0.43 ±0.17 | −0.69 ±0.43 | −0.38 ±0.39 | −0.35 ±0.38 | 0.027 ±0.003 | 0.30 ±0.06 | 0.17 ±0.06 | 0.48 ±0.08 |
| REINFORCE ROUGE ×100 | 71.8 ±0.7 | 5.5 ±0.4 | 93.3 ±0.1 | 2.18 ±0.12 | −0.03 ±1.10 | 0.01 ±0.12 | 0.18 ±0.68 | 0.15 ±0.16 | −0.05 ±0.11 | 0.55 ±0.13 | −0.74 ±0.31 | −0.52 ±0.29 | −0.55 ±0.32 | 0.086 ±0.005 | 0.20 ±0.05 | 0.20 ±0.06 | |
| REINFORCE ROUGE ×1k | 71.6 ±0.7 | 5.4 ±0.4 | 93.3 ±0.1 | 19.59 ±1.16 | −0.01 ±1.13 | 0.07 ±0.05 | 0.23 ±0.75 | 0.19 ±0.16 | −0.09 ±0.10 | 0.57 ±0.13 | −0.70 ±0.31 | −0.50 ±0.27 | −0.53 ±0.30 | 0.618 ±0.017 | 0.21 ±0.05 | 0.21 ±0.06 | |
| Random | | | | | | | | | | | | | | | 0.11 ±0.04 | 0.09 ±0.03 | |

Table 6: Performance of the soft metrics on three tasks. Direct Optimization: hard ChrF, BLEU, and ROUGE of the most likely string after 500 optimization steps from a random distribution, averaged over 200 references and three output lengths, and the time per optimization on one CPU core. Training a Translation Model: gain in hard ChrF, BLEU, and ROUGE on the test set over continued cross-entropy training with 10,000, 20,000, and all 160,000 segments, with ± standard deviation over three seeds, and the time per training step measured over 500 steps on one A100 GPU. Locating Translation Errors: mean reciprocal rank of the replaced source word, ranked by the gradient with respect to the source embeddings, and of the output word aligned to it, ranked by the gradient with respect to the output probabilities or by the soft match scores. Unless stated otherwise, ± shows the 95% confidence interval.

and marginalize over next characters to estimate position-wise character distributions.

With cached next-character distributions, the worst-case time complexity is $\mathcal{O}(LVm + KLmC)$, where $L$ is the number of token positions, $V$ is the token vocabulary size, $m$ is the maximum character length of a token, $K$ is the number of samples, and $C$ is the character vocabulary size. Crucially, this strategy has a linear dependency on $L$.

**Approximation and speed.** The stochastic algorithm trades off the number of samples $K$ and therefore speed against the approximation quality of the estimation. Given that dynamic programming algorithm $Q^E$ gives the exact distributions, we show the trade-off between distribution divergence and time taken by $Q^S$ compared to $Q^E$. For reporting divergence of resulting distributions, we measure (a) KL divergence (b) Total variation distance (c) Expected top-1 character match between the stochastic and exact algorithm, defined as:

$$\frac{1}{J} \sum_{j=1}^{J} \mathbb{1}\left[\arg\max_{c \in \mathcal{C}} Q_j^{\mathrm{E}}(c) = \arg\max_{c \in \mathcal{C}} Q_j^{\mathrm{S}}(c)\right] \tag{28}$$

| **Samples** | 1 | 10 | 100 | 1000 |
|---|---|---|---|---|
| **Time (s)** | 0.4 | 2.0 | 9.9 | 51.0 |
| **KL-Divergence** | 0.929 | 0.308 | 0.059 | 0.007 |
| **Total Variation** | 0.320 | 0.170 | 0.070 | 0.020 |
| **Top Character Match** | 0.195 | 0.330 | 0.662 | 0.863 |

Table 7: Trade-off between speed and approximation quality for stochastic estimation $Q^S$, shown across 5 random splits of 100 data points with varying number of samples. The exact DP algorithm $Q^E$ takes 15.9s to run on average over the splits.

where $j$ indexes character positions. We report this speed-accuracy trade-off in Table 7.

**Differentiability and gradient approximation.** Both $Q^E$ and $Q^S$ given the sampled paths are differentiable, since every character probability is built by simply adding or normalizing $P_t(v)$ for a number of tokens. The sampling of the paths is not differentiable, making the resulting gradient a path-conditioned surrogate with variance depending on number of sampled paths $K$.

▷ $P_t(v)$: token probability; $\varphi(v)$: token's character sequence
$L \leftarrow |P|, \quad m \leftarrow \max_v |\varphi(v)|$
▷ $D[s]$: probability of having emitted exactly $s$ characters
$D \leftarrow \mathbf{0}_{Lm+1}, \quad D[0] \leftarrow 1$
▷ $Q[j, c]$: accumulated $c$'s probability mass at position $j$
$Q \leftarrow \mathbf{0}_{Lm \times |\mathcal{C}|}$
**for** $t = 1, ..., L$ **do**
 ▷ $D'$ is the updated D after this token step
 $D' \leftarrow \mathbf{0}_{Lm+1}$
 **for each** possible start position $s$ **do**
  **for each** token $v \in \mathcal{V}$ **do**
   $\text{mass} \leftarrow D[s] \cdot P_t(v)$
   ▷ Place the token's characters starting at $s$
   **for each** character $c$ at offset $r$ **in** $\varphi(v)$ **do**
    $Q[s + r, c] \leftarrow Q[s + r, c] + \text{mass}$
   ▷ Update the probability of the total length
   $D'[s + |\varphi(v)|] \leftarrow D'[s + |\varphi(v)|] + \text{mass}$
 ▷ $D'$ is a valid distribution summing **to** 1
 $D \leftarrow D'$
**for** $j = 0, ..., Lm - 1$ **do**
 ▷ The row sum is the probability that position $j$ exists
 $\text{total} \leftarrow \sum_{c \in \mathcal{C}} Q[j, c]$
 **if** $\text{total} > 0$ **then**
  ▷ Normalized Q is the prob. distribution over chars
  $Q[j, \cdot] \leftarrow \frac{Q[j, \cdot]}{\text{total}}$
**return** $Q$

Algorithm 1: Exact subword-to-character conversion using dynamic programming.

▷ Construct key-value prefix index, where key is character history (prefix) and value is a token id that can be continued from this prefix alongside the next character
$\mathcal{I} \leftarrow \text{BuildPrefixIndex}(\varphi, V, C)$
▷ At each position sample tokens from the softmax distribution independently
$z^{(1)}, ..., z^{(K)} \leftarrow \text{Sample}(P, K)$
▷ Follow sampled token paths to construct character distributions
▷ NextCharDistribution: aggregates probabilities of tokens matching prefix $h$ by next character, then normalize.
$\mathcal{R} \leftarrow \varnothing$
**for** $k = 1, ..., K$ **do**
 $Q^{(k)} \leftarrow []$
 **for** $t = 1, ..., |z^{(k)}|$ **do**
  $v \leftarrow z_t^{(k)}, \quad h \leftarrow \varepsilon$
  **for** $c \in \varphi(v)$ **do**
   **if** $(t, h) \notin \mathcal{R}$ **then**
    $\mathcal{R}[t, h] \leftarrow \text{NextCharDistribution}(P_t, \mathcal{I}[h])$
   $\text{Append}(Q^{(k)}, \mathcal{R}[t, h])$
   $h \leftarrow h + c$
▷ Average paths at each absolute character position
**for** $j = 1, ..., \max_k |Q^{(k)}|$ **do**
 $A_j \leftarrow \{k : j \leq |Q^{(k)}|\}$
 $\hat{Q}_j \leftarrow \frac{1}{|A_j|} \sum_{k \in A_j} Q_j^{(k)}$
**return** $\hat{Q}$

Algorithm 2: Stochastic subword-to-character conversion, taking $P$, $\varphi$, and number of samples $K$.

## E Miscellaneous Details

**Gradient estimation.** Finite differences approximate the gradient by perturbing the input by a small step $\varepsilon$ in each dimension. For a sequence of length $L$ and vocabulary size $|V|$, the pointwise gradient estimate at position $i$ and token $v$ is computed as:

$$\underset{z_{i,v}}{\nabla} \underset{\substack{h \sim \vec{h} \\ r \sim \vec{r}}}{\mathbb{E}} [f_{\text{hard}}(h, r)] \approx \frac{\underset{Z + \varepsilon E_{i,v}}{\hat{\mathbb{E}}} [f_{\text{hard}}] - \underset{Z - \varepsilon E_{i,v}}{\hat{\mathbb{E}}} [f_{\text{hard}}]}{2\varepsilon} \tag{29}$$

The REINFORCE (Williams, 1992) algorithm draws $K$ independent sample pairs $h^{(k)} \sim \vec{h}$ and $r^{(k)} \sim \vec{r}$ and subtracts the sample-mean baseline $\mu$ to reduce variance:

$$\begin{aligned} \nabla \mathbb{E}_{\substack{h \sim \vec{h} \\ r \sim \vec{r}}} [f_{\text{hard}}(h, r)] \approx \frac{1}{K} \sum_{k=1}^{K} \left( f_{\text{hard}}\left(h^{(k)}, r^{(k)}\right) - \mu \right) \\ \cdot \nabla \left( \log \Pr\left(h^{(k)} \mid \vec{h}\right) + \log \Pr\left(r^{(k)} \mid \vec{r}\right) \right) \end{aligned} \tag{30}$$

**Probabilistic and Fixed reference.** In most applications the reference $r$ is a fixed sequence and $\vec{r}$ is its one-hot encoding. Then $\text{count}'(g, r) = \text{count}(g, r)$ and $\sigma_r^2(g) = 0$, and the soft match can be computed without enumerating all $n$-grams. Since $\text{count}(g, r) = 0$ if $g$ does not appear in $r$, we can write the soft match as a sum over just the $n$-grams of $r$. This makes calculating the soft metrics much more efficient.

For unigrams, the sum over $V$ can be computed directly, with $\text{count}'(x, h) = \sum_i \vec{h}_i(x)$ and $\sigma_h^2(x) = \sum_i \vec{h}_i(x) \left(1 - \vec{h}_i(x)\right)$, and analogously for $\vec{r}$. For $n \geq 2$, the sum has up to $|V|^n$ non-zero terms in general.

**Direct Optimization Hyperparameters.** 200 WMT26 reference texts with 10 to 49 words, output lengths of 0.8, 1.0, and 1.2 times the reference, and random logit initialization from $\mathcal{N}(0, 1)$. Optimized with Adam with learning rate 0.1 for 500 steps, evaluated with hard metrics on the most likely string.

**Translation Experiment Hyperparameters.** Timing is measured over 500 steps on one A100 GPU. We used IWSLT14 (EnDe) with 10,000, 20,000, or all 160,000 training segments, 1,000 held-out dev segments, and 6,750 test segments. We use a Transformer with 4 encoder and 4 decoder layers, dimension 256, 4 attention heads, feed-forward size 1024, dropout 0.3, an 8,000-token BPE vocabulary trained on each training set, and greedy decoding. Optimized with Adam ($\beta_1 = 0.9$, $\beta_2 = 0.98$), batch size 4096 tokens, label smoothing 0.1, and gradient clipping 1.0. We evaluate every 1,000 steps, stop early after 5 evaluations without improvement, select the model with best dev BLEU, and average over 3 seeds. Cross-entropy (CE) pretraining for up to 60,000 steps with learning rate $5 \cdot 10^{-4}$ and 4,000 warmup steps, followed by continued training for up to 15,000 steps with learning rate $10^{-4}$ and no warmup.